\documentclass[10pt,twocolumn,letterpaper]{article}

\usepackage{wacv}              

\definecolor{wacvblue}{rgb}{0.21,0.49,0.74}
\usepackage[pagebackref,breaklinks,colorlinks,allcolors=wacvblue]{hyperref}

\def\wacvPaperID{26} 
\def\confName{WACV}
\def\confYear{2027}

\title{Rethinking Synthetic Data Hardness: Generative Models Favour Hard Samples%
\thanks{Accepted to the WACV 2027 Workshop on Data4VFM (non-archival).  
This is the arXiv version of the paper.}
}

\author{Pawe\l{} Pukowski\\
Poznan University of Life Sciences\\
{\tt\small pawel.piotr.pukowski@gmail.com}
\and
Raffaele Marchesi\\
Fondazione Bruno Kessler, Trento, Italy\\
{\tt\small rmarchesi@fbk.eu}
\and
Venet Osmani\\Queen Mary University of London, London, UK\\
{\tt\small v.osmani@qmul.ac.uk}
}

\begin{document}
\maketitle
\begin{abstract}
Prioritizing hard training samples improves classifier generalization on real data, which has motivated development of recent hardness-aware generative methods. These approaches operate under the premise that standard generative models predominantly synthesize easy samples. In this work, we test this assumption by tracking the hardness spectrum of synthetic data across the training trajectory of class-conditional diffusion models (EDM) and generative adversarial networks (StyleGAN2-ADA) on CIFAR-100 and Tiny ImageNet. Contrary to prevailing assumptions, we find that synthetic data remains consistently skewed toward higher hardness relative to real data throughout training. As generators converge and image fidelity (FID and IS) improves, the synthetic hardness distribution shifts toward easier samples, yet retains a residual bias toward higher difficulty even at convergence. Crucially, training classifiers on hardness-stratified synthetic subsets reveals that downstream utility decreases monotonically with sample hardness: classifiers trained on the easiest synthetic samples achieve nearly double the test accuracy of those trained on the hardest samples. This reversal occurs likely because classifier-based hardness metrics conflate informative boundary examples with unrealistic generative artifacts, demonstrating that sample hardness cannot serve as a direct proxy for synthetic data utility without accounting for sample plausibility.
\end{abstract}    
\section{Introduction}
\label{sec:intro}

Sample hardness is a critical property in machine learning: quantifying how difficult an instance is for a model helps identify informative samples that enhance generalization \cite{lin2017focal, maini2022characterizing, arriaga2023difficulty, tao2023dual}, prune low-value data \cite{swayamdipta2020dataset, paul2021deep, sorscher2022beyond, seedat2022data}, and detect label noise \cite{paul2021deep, maini2022characterizing, jia2023learning}. Because prioritizing hard samples during classifier training improves both efficiency and downstream performance \cite{wang2021survey, yuan2025instance}, recent work has developed hardness-aware generative methods to increase the representation of hard instances. These approaches include modifying generator loss functions \cite{vandenhende2019three, pennisi2021self}, training generators exclusively on hard real points \cite{ferracci2024targeted}, or conditioning models on target difficulty scores \cite{wang2026difficulty}.

However, the underlying premise of these methods—that standard generative models underrepresent hard samples—remains systematically untested across generative architectures and training dynamics.

In this work, we investigate the hardness spectrum of synthetic data generated by diffusion models (EDM) and generative adversarial networks (StyleGAN) trained from scratch on CIFAR-100 and Tiny ImageNet. Tracking hardness dynamics across training checkpoints reveals that, contrary to prevailing assumptions, synthetic data remains consistently skewed toward higher hardness relative to real data throughout training. As generators converge and image quality (FID and IS) improves, the hardness distribution shifts toward easier samples, yet a residual bias toward harder instances persists even at convergence. Furthermore, evaluating classifiers trained on hardness-stratified synthetic subsets demonstrates that the hardest synthetic samples do not yield the greatest downstream performance.

These results expose a core limitation of conventional hardness metrics: they measure how difficult a sample is for a classifier without identifying the source of that difficulty. Unlike real data, synthetic data is drawn from a learned distribution that may assign probability to unrealistic outcomes. Hence, plausible boundary-defining images and noisy generative artifacts receive indistinguishable hardness scores despite having very different value for learning. This insight contextualizes past empirical observations, such as training instability when targeting hard distributions from scratch \cite{pennisi2021self} and performance degradation when sampling from extreme difficulty bins \cite{wang2026difficulty}. Overall, we show that current hardness measures cannot serve as a direct proxy for synthetic data utility, highlighting two research directions: (i) disentangling plausible, informative hard samples from unrealistic artifacts, and (ii) designing metrics that jointly capture difficulty, plausibility, and utility.

\section{Methodology}
\label{sec:methodology}

\textbf{Datasets.} We conduct our experiments on CIFAR-100 \cite{krizhevsky2009learning} and Tiny ImageNet \cite{deng2009imagenet}, reporting the experimental setup and results for Tiny ImageNet in the appendix.

\textbf{Synthetic data generation.} To evaluate whether hardness dynamics are consistent across generative families, we train both a diffusion model (EDM \cite{karras2022elucidating} with the DDPM++ architecture) and a generative adversarial network (StyleGAN2-ADA \cite{karras2020training}) in a class-conditional setting. Both models are trained from scratch until generation quality converges, saving checkpoints at uniform intervals (details in the appendix). At each checkpoint, we generate a class-balanced synthetic dataset and compute Fréchet Inception Distance (FID) \cite{heusel2017gans} and Inception Score (IS) \cite{salimans2016improved} against the real training set. While we evaluate the full checkpoint trajectory (saved every $\approx$10k kimg for EDM and 5k kimg for StyleGAN), we highlight three key stages for distributional comparisons: \textit{(i)}~\textbf{early-stage training} at the 1st checkpoint ($\approx$10k kimg for EDM; 5k kimg for StyleGAN), \textit{(ii)}~\textbf{mid-stage training} at the 5th checkpoint ($\approx$50k vs.\ 25k kimg) when FID and IS convergence begins to slow, and \textit{(iii)}~\textbf{late-stage training} when metrics plateau at the 28th checkpoint ($\approx$280k kimg) for EDM and 44th checkpoint ($\approx$222k kimg) for StyleGAN. We visually inspect synthetic data in the appendix.

\textbf{Hardness estimation.} To evaluate sample difficulty, we measure the negative logit margin, defined as the difference between the largest incorrect logit and the logit corresponding to the ground-truth class. Negating the margin ensures that higher values correspond to harder samples. While confidence-based metrics and softmax probabilities are also common in the literature \cite{wang2021survey, pennisi2021self, seedat2024dissecting, wang2026difficulty}, we verified all four combinations (margin vs.\ confidence computed over logits vs.\ probabilities) and observed consistent empirical trends across every setting. We report logit margins because they directly characterize decision-boundary proximity without softmax saturation, yielding better-resolved distributions. For the estimator, we use an ensemble of three ResNet-18 models \cite{he2016deep} trained for $200$ epochs ($78.03\%$ top-1 accuracy), averaging instance-level hardness estimates across the ensemble for stability. To verify robustness against estimator quality, we repeated our experiments using an under-trained ensemble stopped at $20$ epochs ($56.03\%$ top-1 accuracy) and confirmed that our findings remain unchanged.

\textbf{Hardness spectrum dynamics.} We quantify the evolution of the synthetic hardness spectrum relative to real data by generating 50,000 synthetic samples (500 per class) at each checkpoint and comparing them against the real CIFAR-100 test set ($N = 10{,}000$). At the dataset level, we discretize hardness estimates into 100 uniform bins to form an empirical probability distribution $P_{\text{syn}}^{(t)}$ for each checkpoint $t$, and measure the Kullback-Leibler divergence, $D_{\text{KL}}(P_{\text{real}} \parallel P_{\text{syn}}^{(t)})$, against the static real test distribution $P_{\text{real}}$. To ensure macro-level distributions do not conceal class-level anomalies, we also compute the class-level mean error $\text{ME}^{(t)} = \frac{1}{C} \sum_{c=1}^C (\bar{h}_{\text{syn}, c}^{(t)} - \bar{h}_{\text{real}, c})$ between average synthetic and real class hardness values $\bar{h}$ across all $C=100$ classes. Finally, we compute Pearson correlations between both divergence measures ($D_{\text{KL}}$, $\text{ME}$) and standard fidelity metrics (IS, FID) across all checkpoints.

\textbf{Utility vs. hardness.} To evaluate downstream utility relative to sample hardness, we train an ensemble of three independently initialized ResNet-18 models on four hardness-stratified subsets. Because baseline hardness varies significantly across categories, global dataset partitioning introduces severe class imbalance; we therefore stratify at the class level. For each class, we rank the 500 generated samples by hardness and construct four overlapping subsets (cohorts 0--3): the easiest 200 samples (cohort 0), ranks 100--300 (cohort 1), ranks 200--400 (cohort 2), and the 200 hardest samples (cohort 3), repeating this evaluation across the early-, mid-, and late-stage checkpoints.
\section{Results and discussion}
\label{sec:results}

\begin{figure}[t!]
  \centering
  \includegraphics[width=\linewidth]{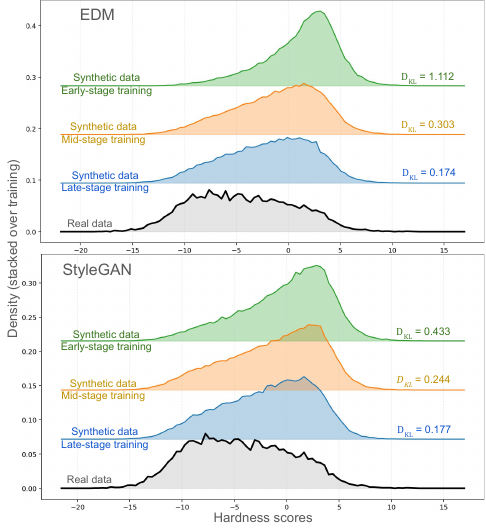}
   \caption{\textbf{Dataset-level hardness spectra on CIFAR-100.} Stacked densities of negative logit margin hardness (higher values indicate harder samples) for EDM (top) and StyleGAN (bottom) across training stages versus real test data (black), with $D_{\text{KL}}$ annotated. Both models remain skewed hard and miss the easiest real tail even at convergence.}
   \label{fig:dataset_level_hardness_spectra_cifar}
\end{figure}

\textbf{Dataset-level analysis.} We start by analyzing the dataset-level hardness spectra in Fig.~\ref{fig:dataset_level_hardness_spectra_cifar}. Across both generative architectures, the hardness spectra of synthetic data are notably skewed towards harder samples compared to real data throughout training. This is evidenced by the empirical probability distributions shifting toward more positive values with higher peaks than the real data distribution. While these visual cues illustrate the broad distributional gap, tracking the Kullback-Leibler (KL) divergence relative to the real data provides a precise quantitative lens into how this alignment progresses. Specifically, we observe that the most substantial evolution occurs between early-stage and mid-stage training: for EDM, the KL divergence drops sharply from $1.112$ to $0.303$, while StyleGAN drops from $0.433$ to $0.244$. Following this initial phase, the rate of convergence slows down significantly, reaching $0.174$ for EDM and $0.177$ for StyleGAN during late-stage training as quality metrics plateau. Even at this convergence stage, synthetic spectra persistently miss the easiest tail of the real data distribution. We hypothesize that this foundational deficit—alongside potential boundary-adjacent or weakly adversarial artifacts—may help explain why classifiers trained solely on synthetic data frequently underperform. Specifically, prior work has shown that the presence of low-hardness prototypes in the training set is paramount for successful generalization \cite{sorscher2022beyond}, and our results indicate that generative models struggle with producing such data. Similar distributional dynamics and convergence trends hold on Tiny ImageNet (see appendix).

\begin{figure}[t]
  \centering
  \includegraphics[width=\linewidth]{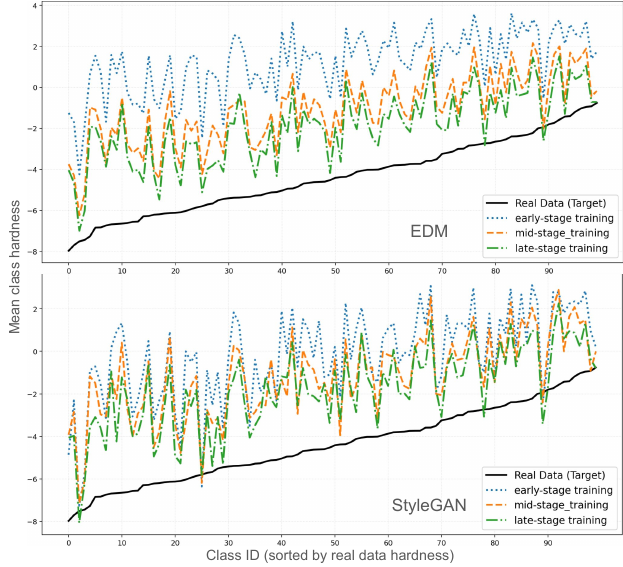}
   \caption{\textbf{Class-level mean hardness on CIFAR-100.} Mean hardness per class for EDM (top) and StyleGAN (bottom) across training stages, sorted by real-data hardness (black; higher indicates harder). Synthetic hardness follows the global upward trend but exhibits strong class-level volatility.}
   \label{fig:class_level_hardness_spectra_cifar}
\end{figure}

\textbf{Class-level analysis.} Turning to a class-level perspective in Fig.~\ref{fig:class_level_hardness_spectra_cifar}, we evaluate whether these hardness dynamics remain consistent across individual categories. Quantifying the shifts using the mean error between synthetic and real class distributions reveals a trajectory that mirrors the dataset-level KL divergence: the mean error drops sharply between early-stage and mid-stage training—from $2.735$ to $1.361$ for EDM, and from $1.825$ to $1.355$ for StyleGAN—before plateauing during late-stage training at $1.003$ and $1.055$, respectively. Similar trends were observed on Tiny ImageNet. When classes are ordered by their real-data hardness, the synthetic distributions display an overarching upward trend across both architectures, backed by strong positive correlations ranging from $0.7675$ to $0.8645$ for StyleGAN and from $0.7380$ to $0.8587$ for EDM, with correlation strengthening over training time. Nevertheless, this trajectory is marked by severe, chaotic fluctuations where individual categories deviate drastically from the expected order, with some intrinsically hard classes yielding lower synthetic hardness than much simpler ones. This high local volatility demonstrates that while a broad global trend exists, fine-grained generative performance remains largely agnostic to individual class hardness. Interestingly, some of these class-level fluctuations are model-agnostic, while others are model-specific. For instance, both EDM and StyleGAN generate samples with notably low synthetic hardness for class at $x=89$ (\textit{willow tree}), yet EDM produces substantially easier samples for class at $x=93$ (\textit{man}) than StyleGAN. In future work, it would be valuable to investigate whether such discrepancies stem from EDM's superior overall sample fidelity (see FIDs in Fig.~\ref{fig:fidelity_vs_hardness_cifar} in the appendix) or from architectural inductive biases that favor specific visual categories. More broadly, characterizing the intrinsic visual or data-related properties that separate classes where generative models synthesize easy samples from those where they struggle remains an open question.

\textbf{Hardness spectra vs. synthetic fidelity.} In all our experiments we find very strong Pearson correlation between the fidelity measures (Inception Score and Fréchet Inception Distance) and the hardness-based divergence measures used (mean error and KL divergence) of magnitude $|r| > 0.87$ across all checkpoints (see Fig.~\ref{fig:fidelity_vs_hardness_cifar} in the appendix). These dynamics reveal a natural progression in generative modeling: early in training, models fail to capture the underlying data manifold and predominantly output unstructured noise, which classifiers flag as high-hardness samples. As training advances and distributional alignment improves—reflected by improving FID and IS—the models synthesize more coherent, class-consistent samples, driving the hardness spectra down toward the real data distribution. 

However, because fidelity metrics like FID and IS do not directly measure downstream task utility, an important ambiguity remains. While prior work shows that hard \textit{real} samples often provide the strongest training signal for generalization \cite{lin2017focal, maini2022characterizing, arriaga2023difficulty, tao2023dual}, hardness metrics alone cannot distinguish between genuinely informative edge cases and degraded generative artifacts. Consequently, whether synthetic sample hardness correlates positively or negatively with downstream accuracy remains unclear.

\begin{figure}[t]
  \centering
  \includegraphics[width=\linewidth]{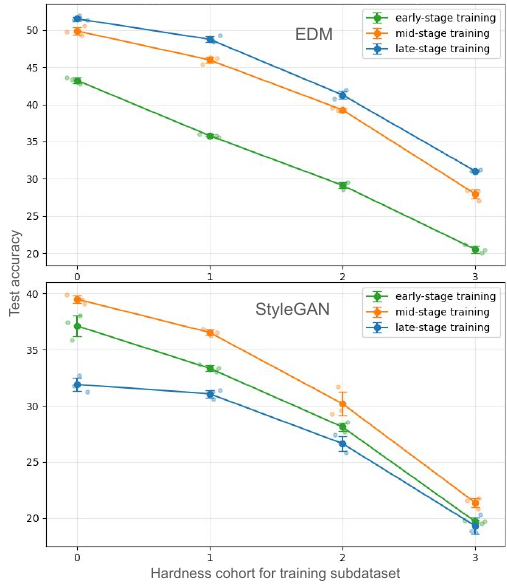}
   \caption{\textbf{Downstream test accuracy across hardness-stratified cohorts on CIFAR-100.} Accuracy of three-model ResNet-18 ensembles trained on 200 synthetic samples per class (cohort 0: easiest 200; cohort 1: ranks 100--300; cohort 2: ranks 200--400; cohort 3: hardest 200). Utility decreases monotonically with hardness, and late-stage StyleGAN underperforms earlier checkpoints despite higher fidelity.}
   \label{fig:hardness_vs_utility_cifar}
\end{figure}

\textbf{Utility vs. hardness.} Our utility-versus-hardness experiment reveals two key insights. First, contrary to established findings on real data—where hard samples typically carry the richest signal for generalization \cite{lin2017focal, maini2022characterizing, arriaga2023difficulty, tao2023dual}—training on the \textit{easiest} synthetic samples yields substantially higher downstream accuracy than training on harder ones. We see in Fig.~\ref{fig:hardness_vs_utility_cifar} that for all checkpoints and generative models, the downstream-task utility of synthetic data decreases with hardness. Models trained on top-200 easiest samples perform almost twice as well on the test set as those trained on top-200 hardest samples. This reversal from insights established on real-data likely stems from a fundamental difference in data origin: real samples are drawn directly from the true underlying distribution, whereas synthetic samples are drawn from an imperfect learned approximation. Consequently, high-hardness samples arise from distinct failure modes in each regime. In real datasets, hard examples usually reflect genuine semantic ambiguity, rare edge cases, or occasional label or Gaussian noise; in synthetic datasets, however, high hardness predominantly captures out-of-manifold generative artifacts that bear little resemblance to the target class. Currently developed hardness estimators cannot separate these uninformative, visually nonsensical artifacts from genuinely informative edge cases. As a result, naively transferring hardness-aware training or sampling heuristics from real to synthetic regimes is problematic. In particular, while recent hardness-aware generative approaches demonstrate strong empirical gains \cite{vandenhende2019three, pennisi2021self, ferracci2024targeted, wang2026difficulty}, our findings challenge the common assumption that generative models inherently underproduce hard examples—suggesting instead that their benefits may stem from mechanisms other than simply upweighting high-hardness regions.

Second, much like standard fidelity metrics (FID and IS) \citep{ravuri2019classification, jiralerspong2023feature}, hardness spectra alone do not reliably predict downstream task utility. Specifically, for StyleGAN, although image fidelity improves and the synthetic hardness distribution progressively aligns with real data over training, samples from the late-stage checkpoint yield the \textit{lowest} downstream accuracy—performing even worse than data generated at the early-stage checkpoint. Conversely, EDM exhibits the opposite trend, where downstream performance aligns with the fidelity measures and hardness spectra convergence. This demonstrates that measures related to the hardness spectrum do not align with the downstream-task performance of the generative model, underscoring the need for evaluation metrics tailored directly to downstream utility rather than purely distributional matching.

\textbf{Conclusion.} Across EDM and StyleGAN2-ADA trained from scratch on CIFAR-100 and Tiny ImageNet, our results refute the premise that standard generative models predominantly synthesize easy samples. Synthetic hardness spectra remain skewed toward higher difficulty throughout training and underrepresent the easiest real tail even at convergence. Although hardness divergences closely track FID and IS, downstream accuracy decreases monotonically with synthetic hardness—showing that classifier-based hardness metrics conflate informative boundary cases with out-of-manifold artifacts. Advancing hardness-aware generation therefore requires disentangling plausibility from classifier difficulty and developing metrics aligned directly with downstream utility.
{
    \small
    \bibliographystyle{ieeenat_fullname}
    \bibliography{main}
}

\appendix
\section{Appendix}
\label{sec:appendix}

\subsection*{Experimental setup}
\textbf{Training generative models.} We train class-conditional Elucidating Diffusion Models (EDM \cite{karras2022elucidating} with the DDPM++ architecture) and StyleGAN2-ADA \cite{karras2020training} from scratch on CIFAR-100 ($32\times32$, 100 classes, 50,000 training images) and Tiny ImageNet ($64\times64$, 200 classes, 100,000 training images). Following standard convention, training duration is tracked in thousands of images processed (kimg). On CIFAR-100, EDM is trained with a batch size of 512 using the Adam optimizer ($\text{lr}=10^{-3}$) up to 280,282 kimg, saving 28 checkpoints at uniform intervals of $\approx$10,035 kimg; StyleGAN2-ADA is trained with a batch size of 64, horizontal mirroring, and $R_1$ regularization ($\gamma=0.01$) up to 221,760 kimg, saving 44 checkpoints at uniform intervals of 5,040 kimg. On Tiny ImageNet, to accommodate the $4\times$ higher pixel resolution within GPU memory constraints, EDM is trained with a global batch size of 512 accumulated over per-GPU micro-batches of 64 up to 27,597 kimg, saving 11 checkpoints at uniform intervals of $\approx$2,509 kimg; StyleGAN2-ADA is trained with a batch size of 64 and $\gamma=0.01$ up to 65,520 kimg, saving 13 checkpoints at uniform intervals of 5,040 kimg. At each checkpoint, we generate a class-balanced synthetic dataset of 50,000 images (500 samples per class on CIFAR-100; 250 per class on Tiny ImageNet), using an 18-step deterministic Heun sampler for EDM. Fréchet Inception Distance (FID) \cite{heusel2017gans} and Inception Score (IS) \cite{salimans2016improved} are computed against the full real training set.

\textbf{Training ResNet-18 on CIFAR-100.} To estimate hardness we use a ResNet-18 variant adapted for low-resolution inputs: the original $7\times7$ convolution and initial max-pooling are replaced with a single $3\times3$ convolution. All models are trained with stochastic gradient descent (SGD) with momentum $0.9$, initial learning rate $0.1$, and weight decay $5 \times 10^{-4}$. The learning rate is multiplied by $0.2$ at epochs 60, 120, and 160. Training runs for 200 epochs with batch size 128. For the \textit{utility vs. hardness} experiments we train the models for 100 epochs, changing the learning rate at epochs 30, 60, and 80.

\textbf{Experimental setup on Tiny ImageNet.} We use the same checkpoint indices for early- and mid-stage training as for CIFAR-100: the 1st checkpoint ($\approx$2.5k kimg for EDM; 5k kimg for StyleGAN) and 5th checkpoint ($\approx$12.5k vs.\ 25k kimg). For late-stage training, we use the 11th checkpoint ($\approx$27.6k kimg) for EDM and the 13th checkpoint ($\approx$65.5k kimg) for StyleGAN. Due to computational constraints we do not repeat the \textit{utility vs. hardness} experiments on Tiny ImageNet, and we use the first three pretrained ResNet-18 variant models (same variant as for the CIFAR-100 experiment) from the Zenodo Model Zoo (top-1 accuracy of $63.9\%$) \citep{schurholt2022model}.

\textbf{Code.} The code allowing to reproduce the figures used in this paper and our experiments is available on GitHub at \href{https://github.com/PawPuk/HardnessUtilityScore}{https://github.com/PawPuk/HardnessUtilityScore}.

\begin{figure}[t!]
  \centering
  \includegraphics[width=\linewidth]{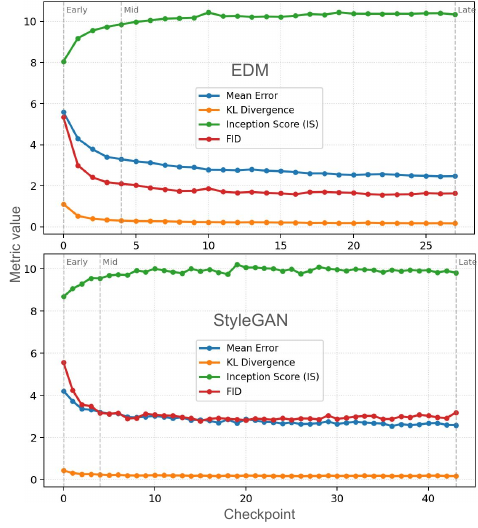}
   \caption{\textbf{Image fidelity vs.\ hardness divergence over training on CIFAR-100.} Evolution of IS, FID, Mean Error (ME), and $D_{\text{KL}}$ across all checkpoints for EDM (top, 28 checkpoints) and StyleGAN (bottom, 44 checkpoints); dashed vertical lines mark early-, mid-, and late-stage checkpoints. Higher IS is better, whereas lower values are better for FID, ME, and $D_{\text{KL}}$. Hardness divergence closely tracks image fidelity throughout training ($|r| > 0.87$).}
   \label{fig:fidelity_vs_hardness_cifar}
\end{figure}

\subsection*{Additional results and discussion}

\begin{figure}[t!]
  \centering
  \includegraphics[width=\linewidth]{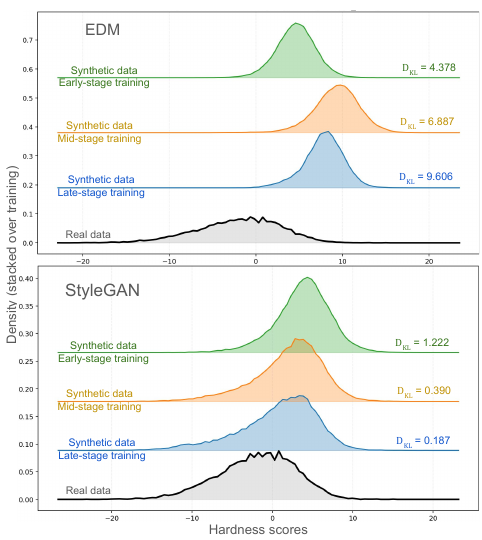}
   \caption{\textbf{Dataset-level hardness spectra on Tiny ImageNet across training.} Stacked density distributions of hardness scores (higher values indicate harder samples) for EDM (top) and StyleGAN (bottom) versus real data (black). StyleGAN mirrors the CIFAR-100 convergence trend ($D_{\text{KL}}: 1.222 \to 0.187$), whereas EDM's training divergence shifts its distribution progressively away from real data ($D_{\text{KL}}: 4.378 \to 9.606$).}
\label{fig:dataset_level_hardness_spectra_tinyimagenet}
\end{figure}

\begin{figure}[t!]
  \centering
  \includegraphics[width=\linewidth]{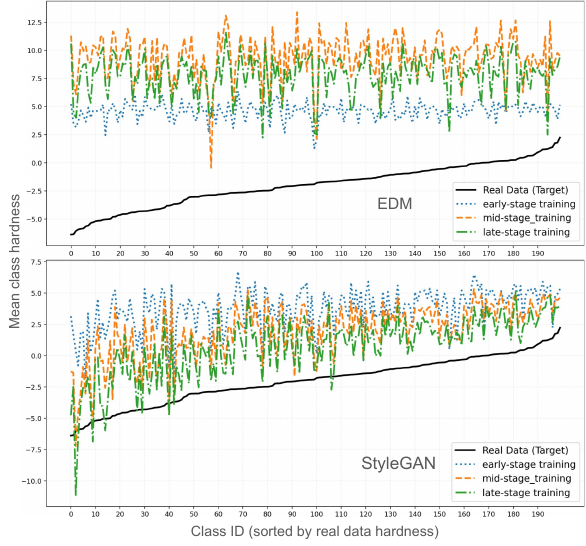}
   \caption{\textbf{Class-level mean hardness on Tiny ImageNet.} Average hardness across all 200 classes sorted by real-data hardness (solid black curve) for EDM (top) and StyleGAN (bottom). StyleGAN follows the upward real-data trend with strong local fluctuations, whereas EDM collapses to uniformly high hardness across classes after training diverges.}
   \label{fig:class_level_hardness_spectra_tinyimagenet}
\end{figure}

\begin{figure}[t!]
  \centering
  \includegraphics[width=\linewidth]{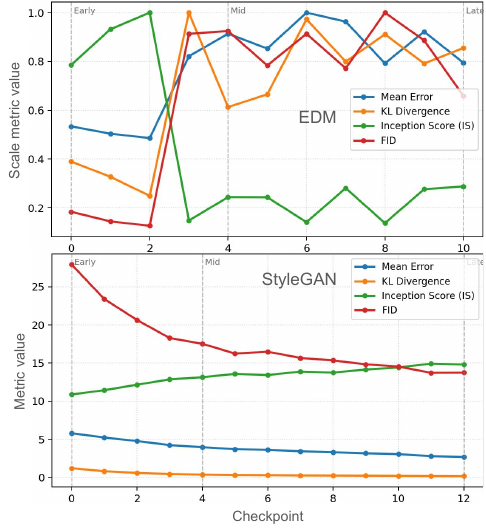}
   \caption{\textbf{Image fidelity vs.\ hardness divergence over training on Tiny ImageNet.} Trajectories of IS, FID, ME, and $D_{\text{KL}}$ for EDM (top, 11 checkpoints; metrics min-max normalized to $[0,1]$ to visualize the FID spike to $324.764$) and StyleGAN (bottom, 13 checkpoints). Higher IS is better; lower values are better for all other metrics. Even during EDM's collapse after checkpoint 3, hardness metrics tightly track FID and IS ($|r| \ge 0.89$).}
   \label{fig:fidelity_vs_hardness_tinyimagenet}
\end{figure}

\textbf{Tiny ImageNet Results and Training Anomalies.} As shown in Figures~\ref{fig:dataset_level_hardness_spectra_tinyimagenet}, \ref{fig:class_level_hardness_spectra_tinyimagenet}, and \ref{fig:fidelity_vs_hardness_tinyimagenet}, our results on Tiny ImageNet largely mirror those on CIFAR-100. For StyleGAN, the synthetic hardness spectra follow the exact same trajectory: they are heavily skewed toward harder samples initially and progressively converge toward the real data distribution over training.

In contrast, the EDM experiments on Tiny ImageNet do not exhibit this convergence pattern. This deviation is not an intrinsic architectural failure, but rather the result of a training divergence: while initial generation quality improves slightly—with FID dropping from $65.375$ at the 1st checkpoint ($\approx$2.5k kimg) to $44.993$ at the 3rd checkpoint ($\approx$7.5k kimg)—training subsequently breaks down, causing FID to skyrocket to $324.764$. Although this prevents us from evaluating a complete convergence curve, we include these failed runs because they offer a valuable diagnostic validation. The erratic fluctuations in the EDM hardness spectra precisely track the catastrophic changes in FID and IS (with Pearson correlation magnitude $|r| \ge 0.89$), further reinforcing the tight coupling between hardness dynamics and standard fidelity measures we observed on CIFAR-100.

More broadly, these findings clarify the role of hardness spectra in generative evaluation. Rather than acting as a groundbreaking standalone metric that replaces FID or Inception Score, tracking synthetic hardness serves as an \textit{interpretive diagnostic lens}—illuminating what is happening under the hood when fidelity metrics rise or fall. Furthermore, because FID is notoriously unstable in low-data regimes \citep{goldring2026frechet} (making reliable class-level evaluation difficult) and IS is strictly limited to a dataset-level summary, the tight alignment with hardness metrics is particularly advantageous. Because hardness spectra are computed natively at the instance level, they might offer a natural way to estimate fidelity of generative models at finer granularities. Investigating the utility of hardness tracking for robust class-level and low-data generative evaluation represents an exciting direction for future work.

\begin{figure}[t]
  \centering
  \includegraphics[width=\linewidth]{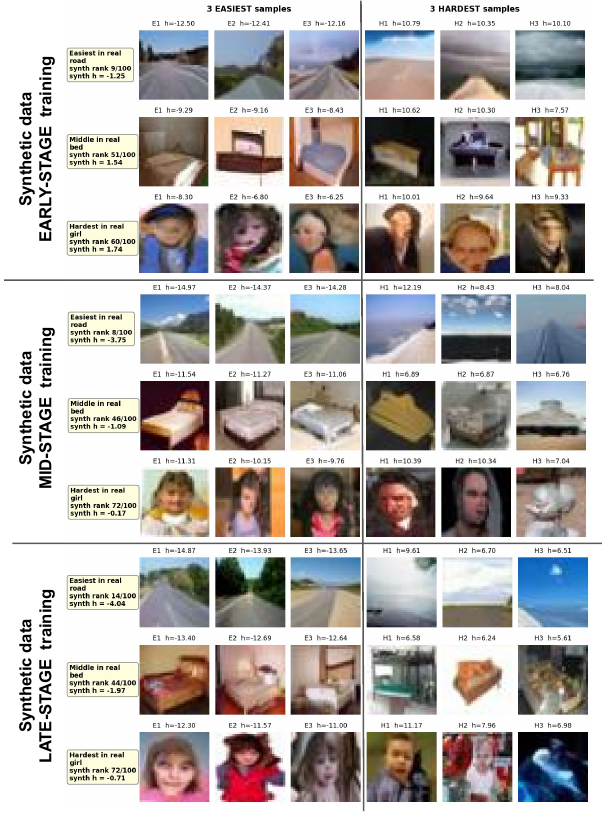}
   \caption{Visual inspection of the synthetic data generated by EDM at different checkpoints (in early-, mid-, and late-stage training). We show the 3 easiest and 3 hardest samples from three classes - the easiest class, the hardest class, and middle-hardness class.}
   \vspace{-5mm}
   \label{fig:edm_synthetic}
\end{figure}

\begin{figure}[t]
  \centering
  \includegraphics[width=\linewidth]{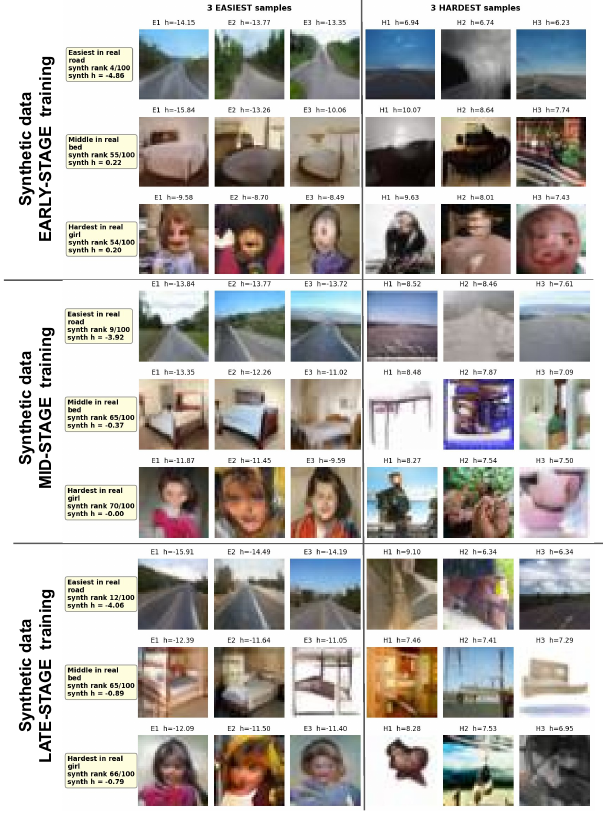}
   \caption{Visual inspection of the synthetic data generated by StyleGAN at different checkpoints (in early-, mid-, and late-stage training).}
   \label{fig:stylegan_synthetic}
   \vspace{-5mm}
\end{figure}

\begin{figure}[t]
  \centering
  \includegraphics[width=\linewidth]{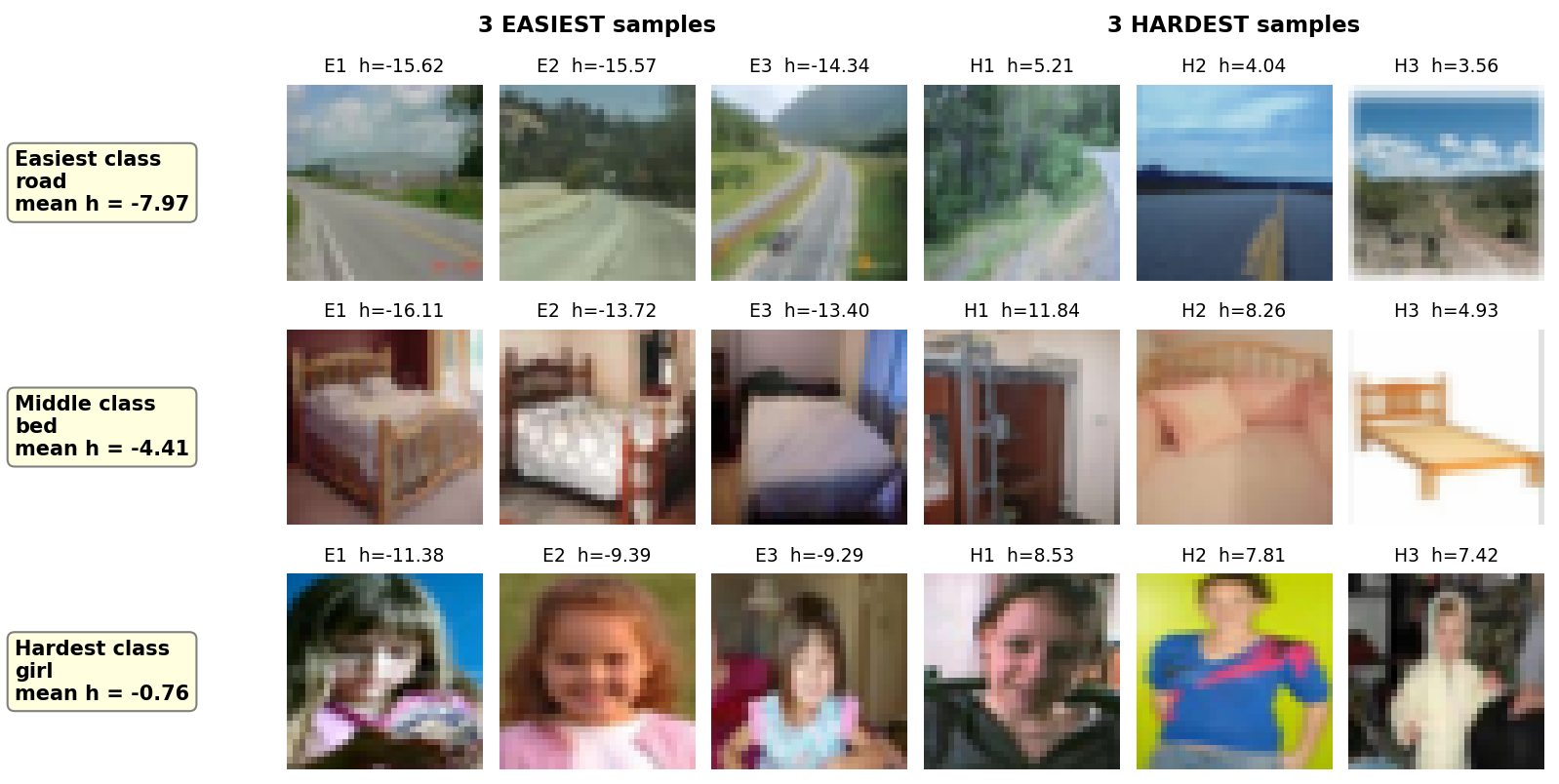}
   \caption{Visual inspection of the real CIFAR-100 data generated.}
   \label{fig:real}
   \vspace{-5mm}
\end{figure}

\textbf{Visual inspection of synthetic data.} We inspect the visual quality of the synthetic data. Specifically, we identify three representative samples by inspecting hardness of hard data. We choose the hardest class (\textit{girl}, $\bar{h}=-7.97$), the easiest class (\textit{road}, $\bar{h}=-4.41$), and the average class (\textit{bed}, $\bar{h}=-4.41$). For each of those classes we choose the three easiest and hardest samples. In Figure \ref{fig:real} we show the samples obtained this way from the real test set to visualise which real test samples the models find the least and most challenging. We do this only for both the samples generated by EDM (Figure \ref{fig:edm_synthetic}), and StyleGAN2-ADA (ref \ref{fig:stylegan_synthetic}).

\end{document}